\documentclass[pdflatex,sn-mathphys-ay]{sn-jnl}
\usepackage{graphicx}
\usepackage{amsmath,amssymb}
\usepackage{booktabs,array}
\newcommand{\Hclass}{\mathcal{H}}
\newcommand{\V}{\mathcal{V}}
\newcommand{\T}{\mathcal{T}}
\newcommand{\Q}{\mathcal{Q}}
\theoremstyle{thmstyleone}
\newtheorem{proposition}{Proposition}
\begin{document}
\title[Learning Actions from Few Demonstrations]{Learning Actions from Few Demonstrations: Evidence Sufficiency, Prediction Certification, and Representational Limits}
\author[1]{\fnm{Yashas} \sur{Hariprasad}}\email{yashas.hariprasad@csueastbay.edu}
\affil[1]{\orgname{California State University-East Bay, Hayward, CA, USA}}
\abstract{Learning an action from few demonstrations requires distinguishing what the observations establish from what is assumed by the learner's representation. We present a controlled symbolic framework that retains all evidence-consistent action programs, certifies target predictions when their outputs agree, and requests additional demonstrations or abstains otherwise. We compare four acquisition policies under a shared 324-program role-based grammar and derive an exact worst-case acquisition policy and an identifiability criterion for finite deterministic query pools. Across 400 synthetic tasks, with a budget of three demonstrations, target-directed EC$^2$ certifies all 16 requested predictions in 80.5\% of ordinary tasks and 55.5\% of initially aliased tasks, compared with 48.0\% and 32.5\% for global entropy. Earlier target certification reduces label use but leaves other contexts less accurately predicted. A controlled omitted-condition experiment further shows that complete agreement within a misspecified grammar can coexist with 59.55\% incorrect predictions. These results distinguish evidence sufficiency, action-model identification, and representation adequacy. The framework provides a reproducible preliminary reference for developing evidence-aware neuro-symbolic learners; its guarantees assume exact symbolic inputs, correct labels, and inclusion of the true rule in the hypothesis class.}
\keywords{Few-shot learning, action models, semantic roles, active learning, version spaces, prediction certification}
\maketitle
\section{Introduction}\label{sec:intro}
Learning from a small number of demonstrations is an important objective in artificial intelligence, particularly when supervision is costly or new tasks must be acquired rapidly. Human-inspired models exploit reusable causal structure and hierarchical priors \citep{lake2015}; one-shot imitation transfers experience from previous tasks \citep{duan2017,finn2017}; and neural meta-learning can exhibit systematic compositional generalization \citep{lake2023}. These advances demonstrate the value of prior structure, but a small demonstration count alone does not establish that the underlying action is identifiable.

Consider demonstrations in which an actor and an instrument share the same color. A rule selecting the object that matches the actor and a rule selecting the object that matches the instrument can explain identical observed transitions, yet disagree on a later scene in which the colors differ. A learner that commits to one explanation may therefore make a prediction not justified by the observed evidence. Furthermore, even agreement among all candidate explanations is insufficient if the learner's representational vocabulary excludes the true rule.

This distinction motivates our central question: given a supplied action grammar and a permissible pool of demonstrations, which predictions are determined by the available evidence, what is the cost of resolving remaining ambiguity, and under which conditions can certification fail? Rather than attempting to learn perception, control, and an action vocabulary simultaneously, we isolate the evidence-acquisition problem in a finite symbolic setting. This permits exhaustive checking of candidate explanations and explicit analysis of conditions under which prediction is or is not justified.

\noindent\textbf{Contributions.} This preliminary study makes four contributions:
\begin{enumerate}
\item A role-based reference framework that separates target prediction certification from full action-model identification through explicit evidence-consistent version spaces.
\item A cost-aware formulation of demonstration acquisition, including an exact finite-instance minimax policy and a necessary and sufficient condition for target identifiability from the available query pool.
\item A comparative study of four acquisition policies across 400 synthetic tasks, quantifying the trade-off between target-specific label efficiency and broader generalization.
\item Controlled failure analyses of unavailable evidence, corrupted labels and representation misspecification, including a teacher-assisted repair that clarifies the supervision required to restore reliable predictions.
\end{enumerate}

\section{Related Work}\label{sec:related}
Briggs's comparison of semantic networks with Sanskrit grammatical analysis emphasizes actions, participant roles, and the distinction between an activity and its result \citep{briggs1985}. We use that representational idea: an action is an event with role bindings and a state change. This is a historical connection, not a claim that a particular language reduces machine-learning sample complexity.

\begin{figure}[t]
\centering\includegraphics[width=.96\columnwidth]{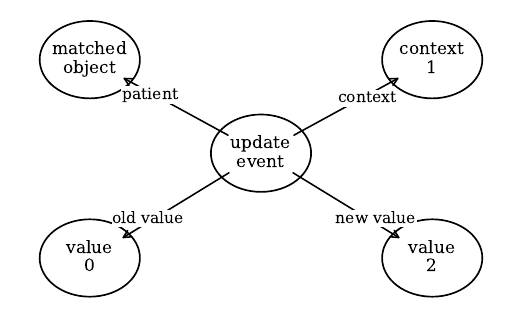}
\caption{An action-centered representation separates the participant being updated, its context, and its old and new values.}
\label{fig:roles}
\end{figure}

Within few-shot and compositional learning, program libraries support reuse of abstractions \citep{ellis2021}; object-centric models learn entities and their interactions \citep{kipf2020,piloto2022}. Relational transition models connect symbolic planning to continuous skills \citep{chitnis2022}. More recent neuro-symbolic imitation learns rules and controllers from a handful of skill demonstrations \citep{lorang2025}. Build on Priors combines vision-language abstraction, planning-domain synthesis, existing controllers, and imitation \citep{lorang2026}.

Recent agentic and compositional approaches further exploit reusable prior knowledge. ENCORE turns demonstrations into evidence for a coding agent that develops policy programs \citep{kang2026}. COIN infers compositional concept latents for few-shot task adaptation \citep{ye2026}. These methods address substantially richer tasks than the exact categorical transitions below. We do not compare their published success rates with ours, because their inputs, prior training, and evaluation environments differ.

A related challenge is semantic grounding: an object slot is not an inferred semantic role. Supplying an actor, instrument, or destination already removes an important learning problem. Active relational-abstraction learning jointly considers interactions and predicate queries \citep{li2023}; CIVIL adds human indications of relevant features and measures teaching effort \citep{dai2026}. These are precedents for studying the source and cost of semantic information.

The distinction also matters for LLMs. PSALM updates possible action semantics from execution feedback \citep{zhu2025}; rule descriptions can be more reliable than examples on particular in-context tasks \citep{fu2026}. Being given an accurate rule and discovering that rule are different experimental conditions.

In active action learning, causal confusion in imitation can be reduced through targeted interventions \citep{dehaan2019}. Action interrogation constructs distinguishing queries between relational models \citep{verma2021}. VSLAM maintains action-model version spaces with sound and complete approximations \citep{aineto2024}; SYNTH learns lifted models with incomplete states and implicit arguments \citep{jansen2025}.

Decision-specific information gathering is also established. EC$^2$ identifies an equivalence class rather than an entire hypothesis \citep{golovin2010}; decision-region determination generalizes the stopping objective \citep{javdani2014}. EPIG prioritizes information useful for downstream prediction \citep{bickford2023}. SYNTRA prunes program-output hypotheses using test inputs and greedy maximin queries \citep{lee2025}. SeqRejectron supplies selective-imitation guarantees under dynamics shift \citep{goel2026}.

This paper builds on these established techniques. Its distinguishing emphasis is a controlled evaluation in which representational resources are held fixed, target-specific and broader transfer are measured separately, and exact costed reference cases and representation failures can be examined directly.

\section{Problem Formulation}\label{sec:formulation}
Figure~\ref{fig:roles} illustrates the action-centered representation. Let an encoded scene $x$ contain three candidate objects, each with a categorical color, shape, and value in $\{0,1,2\}$. Colors and shapes each form a permutation, so every matching selector has exactly one referent. Three supplied role anchors---actor, instrument, and destination---each have a color, shape, and value. They are attributes supplied to the transition function, not learned identities. A binary observable mode $m$ selects a context.

A program $h=(s,e_0,e_1)$ uses one patient selector shared across both modes. Six selectors match a candidate's color or shape to one of the three anchors; three select a literal color. Each effect either copies an anchor value or assigns a literal value. Thus
\begin{equation}
 |\Hclass|=9\times6\times6=324.
\end{equation}
The selected object's value is replaced; every other object value and all descriptive attributes remain unchanged. Assigning the value already present is allowed. This can make a demonstration uninformative. The shared selector, finite vocabulary, mode boundary, and update semantics are substantive prior assumptions.

One demonstration is one complete symbolic transition $(x,y)$ with exact before/after values. It is neither an entire video nor a continuous control trajectory. Given a demonstration set $D$, retain
\begin{equation}
 \V(D)=\{h\in\Hclass:\ \forall(x,y)\in D,\ h(x)=y\}.
\end{equation}
All 324 candidates are evaluated, so candidate search is complete for the declared class. No learned proposal model can silently omit an in-class program.

For a specified unlabeled target batch $\T=(t_1,\ldots,t_n)$, define the signature
\begin{equation}
 \sigma_\T(h)=(h(t_1),\ldots,h(t_n)).
\end{equation}
The target batch is certified only if $\V(D)$ is nonempty and this signature is constant on it. Individual targets can also be certified when other targets remain unresolved. Otherwise the output is abstention or a request for more evidence. An empty version space is a contradiction and never counts as unanimous agreement.

\begin{proposition}[Conditional correctness]\label{prop:correct}
If $h^*\in\Hclass$ and all demonstrated labels are correct, any certified target signature equals $\sigma_\T(h^*)$.
\end{proposition}
\begin{proof}
Every observed label is consistent with $h^*$, hence $h^*\in\V(D)$. If $\sigma_\T$ is constant on the nonempty set $\V(D)$, its common value must equal $\sigma_\T(h^*)$.
\end{proof}
The same argument applies to individual targets. The guarantee is conditional on realizability and label correctness; it does not guarantee coverage, calibration, or physical execution safety.

Table~\ref{tab:ambiguity} illustrates a case of observational ambiguity. Let all candidate values initially be zero, and let the destination value be two. An actor-color selector and an instrument-color selector both update the first object when the two anchor colors equal zero. Both predict $(2,0,0)$. At a target where the instrument color becomes one, they predict $(2,0,0)$ and $(0,2,0)$ respectively. No repetition of the original example separates them. Under an equal prior on these two possible worlds, any forced exact answer has average accuracy at most one half. Our certificate correctly abstains.

\begin{table}[t]
\caption{Identical evidence can support distinct transferred effects. Colors of the three candidates are $(0,1,2)$. The destination value is two in both scenes.}
\label{tab:ambiguity}
\centering\small
\begin{tabular}{@{}lcc@{}}\toprule
 & Demonstration & Target\\\midrule
Actor color & 0 & 0\\
Instrument color & 0 & 1\\
Actor-selector output & $(2,0,0)$ & $(2,0,0)$\\
Instrument-selector output & $(2,0,0)$ & $(0,2,0)$\\\bottomrule
\end{tabular}

\end{table}

\section{Evidence Acquisition Framework}\label{sec:framework}
Let $\Q$ be a finite pool of permissible encoded scenes. Requesting $q$ reveals the exact complete next state $h^*(q)$ at positive cost $c(q)$. A simulator or teacher is therefore an explicit information resource. Labels are requested only after the query is selected. The target states can guide selection, but their true labels are unavailable.

For $V=\V(D)$, let $V_{q,y}=\{h\in V:h(q)=y\}$. Four policies use the same class and labels. Random selection samples an unused pool scene. Greedy maximin minimizes the largest response cell, following the finite-elimination principle used by SYNTRA. Global entropy maximizes $-\sum_y p_y\log_2p_y$, with $p_y=|V_{q,y}|/|V|$. Target EC$^2$ maximizes expected removal of edges joining programs with different target signatures.

Let $E_\T(V)$ count unordered target-disagreeing pairs. The score is
\begin{equation}
 A(q;V)=\frac{E_\T(V)-\sum_y p_yE_\T(V_{q,y})}{c(q)}.
\end{equation}
This is the noiseless, uniform-prior specialization of EC$^2$ \citep{golovin2010}. In the main grid, costs are one. Tied scores are resolved using seeded random selection. Every policy stops once its own target batch is certified; budget and actual labels consumed are both recorded.

\subsection{Cost-aware acquisition and implementation}
Greedy selection need not minimize worst-case total cost. For a nonempty surviving set $V$, a fixed target, and a finite deterministic query pool, set $C(V)=0$ when the target signature is constant on $V$. Otherwise the standard decision-tree recurrence is
\begin{equation}
 C(V)=\min_q\left[c(q)+\max_{y:V_{q,y}\ne\varnothing} C(V_{q,y})\right].
\end{equation}
The minimization includes only queries that split $V$ into at least two nonempty response cells. If no finite policy exists, $C(V)=\infty$. Each informative response cell is a proper subset, permitting memoization by surviving-hypothesis bitmask. The minimizing query and each continuation yield an executable policy.

\begin{proposition}[Optimal worst-case cost]\label{prop:minimax}
For a finite deterministic query pool with strictly positive costs, the recurrence gives the minimum worst-case cost of certifying the target for every true hypothesis in $V$, or infinity if certification is impossible.
\end{proposition}
\begin{proof}
Induct on $|V|$. A target-unanimous set needs no query. Otherwise an informative first query partitions $V$ into proper subsets, and the worst possible consistent response requires the largest continuation cost. By induction, each continuation is optimal; minimizing over informative first queries gives the optimum. A noninformative query cannot improve the version space and only adds positive cost. If no finite continuation policy exists, the optimum is infinite.
\end{proof}
The number of reachable subsets can be exponential. We evaluate the exact solver on eight-program restrictions as finite reference cases, not on the full 324-program grid.

\begin{figure}[t]
\centering\includegraphics[width=.90\linewidth]{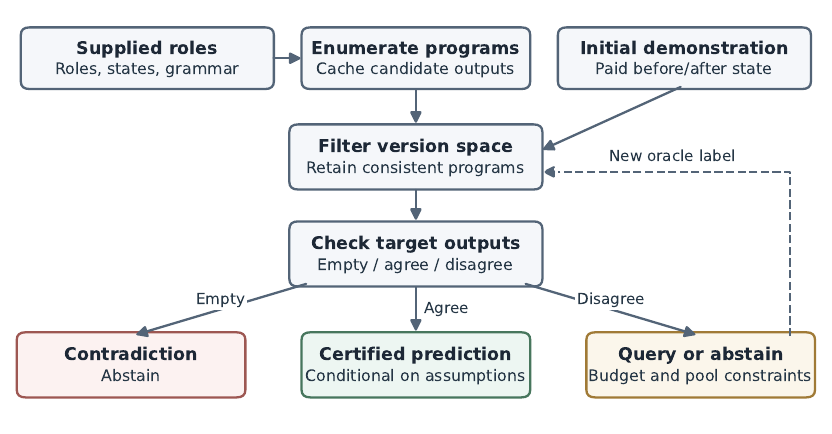}
\caption{Implemented evidence-acquisition pipeline. Supplied symbolic roles and a finite grammar define the candidates. The learner either certifies a target signature, requests an allowed distinguishing observation, or abstains; an empty version space indicates contradiction.}
\label{fig:pipeline}
\end{figure}

Figure~\ref{fig:pipeline} summarizes the implemented pipeline. All candidate outputs on query and target inputs are computed before acquisition. The learner filters candidates with the initial observation, checks the remaining target signatures, and obtains new labels only when needed. Target and test labels are not consulted by the acquisition policy.

\newpage

\noindent\textbf{Procedure (finite demonstration sufficiency).}
\begin{enumerate}
\item Enumerate $\Hclass$ and precompute candidate outputs for the query pool $\Q$ and target batch $\T$.
\item Initialize $V=\V(D)$ from the paid initial observations.
\item If $V=\varnothing$, return contradiction. If the target signature is constant on $V$, return the common signature with a conditional certificate.
\item If the budget is exhausted, the pool is empty, or no informative query is available, return an unresolved prediction set and abstain on disagreeing targets.
\item Select an unused query by the chosen acquisition rule, obtain its label $y$, update $V\leftarrow V_{q,y}$, deduct the query cost, and return to step 3.
\end{enumerate}
The pseudocode describes the certification logic; the experimental policies use their specified selection and stopping rules. For $M=|\Hclass|$, $P=|\Q|$ and $n=|\T|$, caching the query and target outputs uses $O(M(P+n))$ transition evaluations and stored outputs (assuming constant-size symbolic states). Filtering a cached response requires at most $O(M)$ comparisons. Pairwise edge counting can be computed from signature-group sizes rather than storing all hypothesis pairs. In contrast, the exact policy may require exploring up to $2^M$ subsets; this motivates greedy acquisition in the main experiments. These are structural bounds rather than measured scaling results.

\subsection{Identifiability and evidence bounds}
Write $\rho_\Q(h)=(h(q):q\in\Q)$.
\begin{proposition}[Target identifiability]\label{prop:ident}
The entire pool can certify every possible true target output exactly when
\begin{equation}
 \rho_\Q(h)=\rho_\Q(h')\ \Longrightarrow\
 \sigma_\T(h)=\sigma_\T(h'),\qquad h,h'\in V.
\end{equation}
\end{proposition}
\begin{proof}
If two hypotheses agree on every permissible response, no adaptive sequence of those queries distinguishes them. If their target signatures differ, no policy can certify both correctly. Conversely, observing all pool responses identifies a response-equivalence class on which the target signature is constant under the stated condition.
\end{proof}
A violating pair is a checkable impossibility witness. A small hypothesis class alone does not ensure that useful evidence is available.

\noindent\textbf{Passive sample bound.} For a fixed target batch and independent, noiseless demonstrations from one fixed input distribution, if every target-disagreeing alternative differs from $h^*$ on a random demonstration with probability at least $\eta>0$, then a union bound gives failure probability at most $|\Hclass|e^{-k\eta}$. If the demonstration distribution never exercises a relevant mode, $\eta$ can be zero. No fixed number of repeated examples then guarantees target certification.

\section{Experimental Methodology}\label{sec:experiments}

The evaluation addresses four questions: (RQ1) How efficiently can different acquisition policies certify requested predictions? (RQ2) What trade-off arises between target-specific certification and broader transfer? (RQ3) How do evidence availability and unequal costs affect identifiability and query choice? (RQ4) How does certification behave when labels or the representational class are incorrect?

To address these questions, we sampled 200 independent program/scene tasks in each of two regimes. True programs are uniform over the 324 candidates; ordinary categorical values and anchor attributes are independent uniform draws, and candidate colors and shapes are independent uniform permutations. In the ordinary regime, the first scene is independently sampled. In the aliased regime, it has mode zero, candidate shapes equal colors, and the anchors share color, shape, and value. This initial observation deliberately hides several role distinctions; subsequent query scenes are independently sampled in both regimes. The regimes use disjoint seed ranges.

Each task has a fixed pool of 128 unlabeled query scenes, a 16-scene mode-one transductive target batch, 128 fresh mode-one test scenes, and 128 independent mixed-mode test scenes. Scenes are separate draws and may coincide by chance in the finite domain. All policies receive identical initial data, true program, pool, and target inputs. Oracle queries are without replacement; target/test labels never enter acquisition. This is same-family transfer over new scenes, not a held-out-program-family or visual-generalization benchmark.

\begin{table}[t]
\caption{The resource contract. No background learning is performed by our learner; the engineered representation and oracle replace substantial unsolved work.}
\label{tab:resources}
\centering\small
\begin{tabular}{@{}p{100pt}p{139pt}@{}}\toprule
Resource & What the learner receives\\\midrule
Representation & Exact objects, attributes, roles, modes\\
Prior family & All 324 specified transition programs\\
New-task labels & One initial plus at most seven queries\\
Unlabeled information & 128 query scenes; 16 target scenes\\
Teacher & Exact full next state for selected scene\\
Excluded capabilities & Pixel parsing, control, learned grammar\\\bottomrule
\end{tabular}

\end{table}

We distinguish full-batch certification (the fraction of tasks with a nonempty unanimous target signature) from individual-target coverage (the fraction of targets with unanimous predictions). Exact next-state accuracy measures the version-space majority against held-out ground truth, including cases without certification. Actual label use counts the initial observation and acquired demonstrations until stopping or the budget cap. We also report surviving-program count at budgets one through eight. A fixed description-length tie-breaker and a raw-feature nearest-transition copier are secondary diagnostics; the main policy comparison holds the full symbolic prior constant.

Uncertainty is computed over independent task means, with normal 95\% intervals; differences are paired on the same tasks. We do not treat repeated test scenes or budgets as independent samples. The complete grid has 12,800 task-policy-budget rows. Seeds, source hashes, full per-task data, dependency versions, scripts, and exact solver traces accompany the manuscript. The recorded main run took 50.57 seconds on the provided CPU environment; acquisition timings exclude shared prediction-matrix construction and are not full system latency.

New-task labels must be reported separately from prior experience. For example, Duan et al.'s one-shot study uses 140 training tasks with 1,000 trajectories each \citep{duan2017}; Lake and Baroni's compositional meta-learning uses 100,000 generated training episodes \citep{lake2023}. These are properties of different studies, not comparable performance estimates. We recommend a resource vector---background data, supplied structure, target labels, query labels, resets, human effort, and computation---rather than converting unlike resources into one shot count. Here we record labels, supplied structure, pool sizes, and computation. Human teaching time and physical reset costs are unmeasured because the oracle is synthetic.

\section{Results and Analysis}\label{sec:results}
\begin{figure}[t]
\centering\includegraphics[width=.96\textwidth]{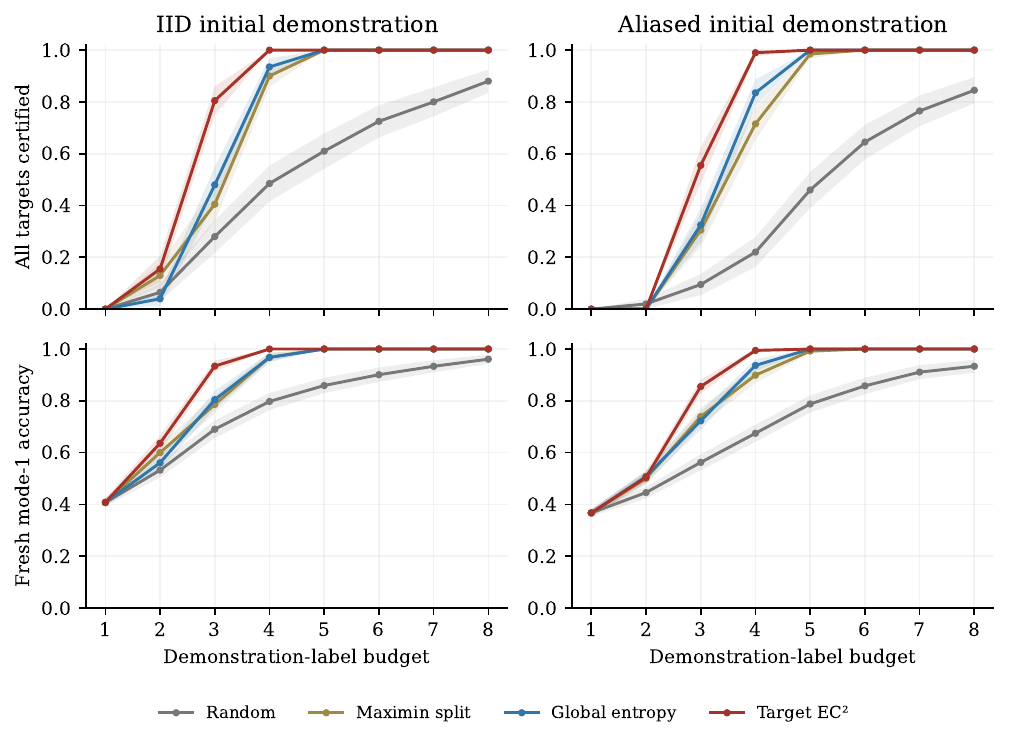}
\caption{Executed main experiment, 200 independent tasks per regime. Top: fraction of tasks for which all 16 mode-one target scenes are certified. Bottom: majority exact-state accuracy on 128 fresh mode-one scenes per task. Bands are task-level normal 95\% intervals. Budgets include the initial transition; all policies stop on target-batch unanimity. The target-directed method is an application of established EC$^2$, with the same grammar and oracle as its comparators.}
\label{fig:curves}
\end{figure}

\subsection{Certification efficiency and broader transfer}
Figure~\ref{fig:curves} reports every budget. Table~\ref{tab:three} makes the three-label point explicit; it is a descriptive point on the curve, not a preregistered threshold. Against global entropy, the paired gain in full-batch certification is 32.5 percentage points in the ordinary regime (95\% interval 24.53--40.47) and 23.0 points in the aliased regime (14.36--31.64). Fresh mode-one majority accuracy improves by 12.95 and 13.23 points. Majority accuracy includes unsupported guesses; certification requires agreement.

\begin{table}[t]
\caption{Three-label cap. Certified is the percentage of tasks with the entire target batch fixed; Accuracy is majority exact-state accuracy (\%) on fresh mode-one scenes. These are different metrics.}
\label{tab:three}
\centering\small
\begin{tabular}{@{}llrr@{}}\toprule
Initial scene & Query policy & Certified & Accuracy\\\midrule
Ordinary & Random & 28.0 & 69.04\\
 & Maximin & 40.5 & 78.60\\
 & Global entropy & 48.0 & 80.46\\
 & Target EC$^2$ & 80.5 & 93.40\\\midrule
Aliased & Random & 9.5 & 56.23\\
 & Maximin & 30.5 & 73.89\\
 & Global entropy & 32.5 & 72.29\\
 & Target EC$^2$ & 55.5 & 85.51\\\bottomrule
\end{tabular}

\end{table}

At cap eight, Target EC$^2$, entropy, and maximin certify every target batch. Random selection certifies 88.0\% of ordinary tasks and 84.5\% of aliased tasks. Target EC$^2$ consumes means of 3.040 and 3.455 labels, versus entropy's 3.545 and 3.840. The paired differences are $-0.505$ labels (95\% interval $[-0.614,-0.396]$) and $-0.385$ ($[-0.495,-0.275]$). These are costs truncated at the cap; unresolved random tasks are censored.

The target-directed advantage does not imply general superiority. At the eight-label cap, mixed-mode majority accuracy is 80.88\% versus entropy's 92.83\% in ordinary tasks, and 86.39\% versus 94.83\% in aliased tasks. Target EC$^2$ leaves more mode-zero effects unresolved because they are unnecessary for the requested mode-one batch. Both policies stop when that batch is certified. Thus the experiment measures selective allocation of information, not a universal reduction in the data required to learn an action.

\begin{table}[t]
\caption{Actual label use and mixed-mode accuracy (\%) at cap eight. Saving target-specific labels leaves other contexts less accurately predicted.}
\label{tab:tradeoff}
\centering\small
\begin{tabular}{@{}llrr@{}}\toprule
Initial scene & Query policy & Labels & Mixed accuracy\\\midrule
Ordinary & Global entropy & 3.545 & 92.83\\
 & Target EC$^2$ & 3.040 & 80.88\\
Aliased & Global entropy & 3.840 & 94.83\\
 & Target EC$^2$ & 3.455 & 86.39\\\bottomrule
\end{tabular}

\end{table}

\begin{figure}[t]
\centering\includegraphics[width=.96\textwidth]{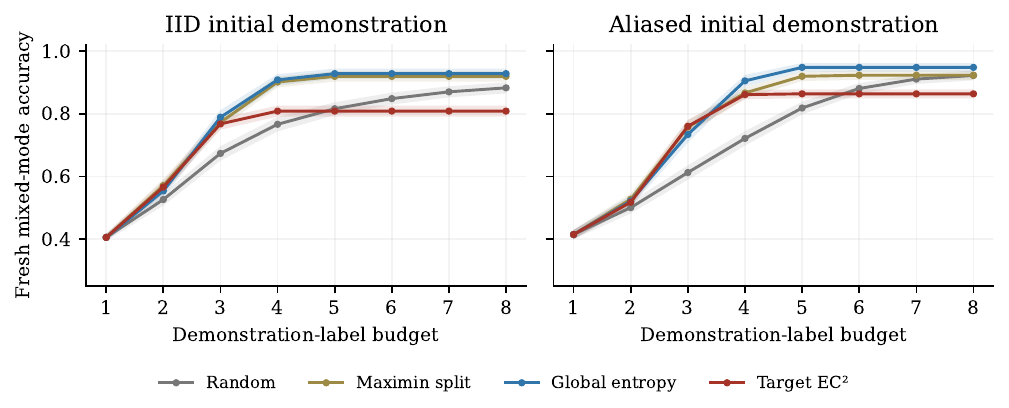}
\caption{Mixed-mode majority accuracy on fresh scenes from both modes. The same target-directed policy that certifies requested mode-one predictions earlier leaves more mode-zero uncertainty unresolved. Every policy stops at target-batch certification. This loss limits the interpretation of target-specific label savings.}
\label{fig:mixed}
\end{figure}

\subsection{Evidence availability and acquisition cost}
Table~\ref{tab:exact} reports three exhaustively checked eight-program restrictions of the same transition grammar. Query inputs differ from target inputs. In the nuisance case, a high-entropy observation reveals information irrelevant to the target. Target EC$^2$ stops after cost one. In the unequal-cost case, a cheap query reveals only the selector; a cost-1.5 query reveals both selector and relevant effect. Greedy target edge cutting buys both, costing 2.5; the exact solver and entropy buy the joint query alone. Relevant choices are strict, independent of tie breaking. Removing that joint query produces a target-disagreeing pair that no permitted query separates. All eight true worlds and every fixed query order were checked. Exact optimality concerns these small instances only.

\begin{table}[t]
\caption{Worst-case total query cost, not demonstration count. The second case prevents interpreting greedy target acquisition as exactly cost-optimal.}
\label{tab:exact}
\centering\small
\begin{tabular}{@{}lrrr@{}}\toprule
Instance & Exact & Entropy & Target EC$^2$\\\midrule
Nuisance & 1 & 2 & 1\\
Unequal costs & 1.5 & 1.5 & 2.5\\
Unidentifiable pool & $\infty$ & $\infty$ & $\infty$\\\bottomrule
\end{tabular}

\end{table}

Alongside the costed reference cases, an independent stress-test harness applied all six object-order permutations to 200 scenes and all 324 programs. All 388,800 checks preserved the correspondingly permuted next state. This verifies a supplied invariance; it does not show that the invariance was learned. When queries were restricted to mode zero, random and entropy policies both had zero certified coverage on fresh mode-one targets at budgets one, two, four, and eight. No acquisition rule can certify that unconstrained effect for every consistent rule from this pool.

\subsection{Robustness and sensitivity analyses}
To assess certification under violated assumptions, we corrupted complete symbolic output labels by changing one candidate value, keeping exact input scenes unchanged. At a requested 10\% corruption rate, 167 of 1,600 labels actually changed (10.44\%). The version space became empty in 57\% of 200 independent replicates; certified coverage fell to 39.43\%. Three replicates still produced an incorrect certificate (1.5\%; Wilson 95\% interval 0.51--4.32\%). Contradiction detection catches many errors but cannot establish oracle correctness. This is a label-corruption test, not a visual-noise experiment.

Beyond incorrect labels, a deliberately omitted condition supplies the strongest negative control. The true rule selects by actor color when actor shape is zero and by instrument color otherwise; both mode-dependent effects copy the destination value. Initial demonstrations come only from the first branch. They uniquely identify an old, unconditional actor-color rule after 4.01 labels on average. On fresh second-branch scenes, that singleton certifies 100\% of predictions but is wrong on 59.55\% (task-cluster bootstrap 95\% interval 58.91--60.17\%). The 200 replicates vary scenes and pools for this one fixed mechanism, rather than representing 200 new mechanisms.

A worked repair uses a manually specified actor/instrument model pair to choose one paid diagnostic counterexample, empties the old class, and \emph{manually} introduces the missing condition. The expanded class has $9^2\times6^2=2,916$ programs. After refiltering all old labels, two extra entropy-selected labels yield 100\% fresh-scene coverage and majority accuracy in the tested replicates, versus random acquisition's 73.02\% coverage and 87.71\% accuracy. The total cost averages $4.01+1+2=7.01$ paid labels, plus human provision of the correct predicate. This exploratory repair is neither autonomous concept discovery nor evidence that two demonstrations learn the full skill. No incorrect repaired certificates were observed; that observation alone is not a distribution-free zero-risk guarantee.

\begin{figure}[t]
\centering\includegraphics[width=.82\linewidth]{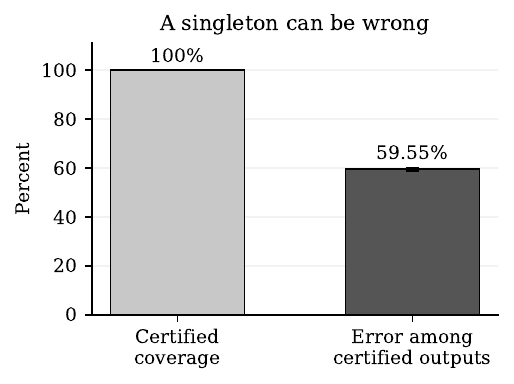}
\caption{Complete apparent certification can coexist with incorrect predictions under an omitted-condition grammar. The constructed mechanism is evaluated on its unobserved branch across 200 independently sampled scene-set replicates. The error bar denotes the task-cluster bootstrap interval for error.}
\label{fig:misspec}
\end{figure}
Figure~\ref{fig:misspec} illustrates the distinction between apparent certification coverage and correctness in the misspecified setting.

In addition to these failure controls, separate post-main analyses varied the free unlabeled resources and tested a second target-aware score. With only one transductive target, Target EC$^2$ certified 98\% of 100 ordinary tasks by three labels, yet fresh mode-one accuracy at cap eight was 73.38\%. With 16 targets, fresh accuracy reached 100\%. On the first 100 frozen main tasks per regime, an exploratory comparison used mutual information between query output and the full target signature, an EPIG-related objective rather than a full EPIG reproduction. At three labels it certified 87\% versus EC$^2$'s 79\% of ordinary tasks, and 68\% versus 63\% of aliased tasks. These exploratory results reinforce the distinction between a specified certificate and action mastery; EC$^2$ is not established as the best acquisition choice. Scripts and all settings are supplied.

Clean experiments produced no incorrect unanimous predictions, as expected under realizability. Full curves, failure cases, secondary baselines, and provenance accompany the study.

\section{Discussion}\label{sec:discussion}

The main result is that a learner does not always need to identify the complete action rule to justify a particular prediction. Target certification is a property of the equivalence class induced by the requested inputs, not of the size of the version space alone. Different action programs may remain plausible while yielding the same target signature. Conversely, even two surviving programs can prevent a certificate if their target outputs disagree. This distinction explains why target-aware acquisition can outperform global uncertainty reduction under a limited budget. In RQ1, three demonstrations suffice to certify the full target batch in 80.5\% of ordinary and 55.5\% of aliased tasks with EC$^2$, but the gap between regimes also demonstrates the importance of the initial evidence.

The advantage in RQ1 is conditional on the requested prediction context. For RQ2, the reduction in average labels at the eight-label cap is accompanied by a decrease in mixed-mode accuracy: 80.88\% rather than 92.83\% in ordinary tasks and 86.39\% rather than 94.83\% in aliased tasks, relative to entropy. The target-oriented policy need not resolve effects that do not influence the mode-one target batch. Consequently, a low demonstration count is meaningful only alongside a specification of the prediction domain and stopping objective. If future deployment spans additional contexts, the target set or acquisition objective must account for that broader scope. The exploratory target-size and mutual-information comparisons reinforce this interpretation: the amount of free target information matters, and EC$^2$ is not uniquely preferred among target-aware scores.

RQ3 distinguishes the number of available observations from their ability to separate competing explanations. Repeated demonstrations from one indistinguishable context cannot resolve a rule difference expressed only elsewhere. Proposition~\ref{prop:ident} gives a precise test for this limitation in the finite setting, and the unidentifiable-pool reference case shows that no acquisition policy can overcome it merely by changing query order. The unequal-cost example also demonstrates that maximizing immediate expected target information per cost does not necessarily minimize total worst-case cost. An exact finite reference policy is useful for diagnosing such failures, although its computational cost limits applicability to larger hypothesis spaces.

RQ4 reveals two distinct failure modes. Corrupted labels can remove the true hypothesis and produce an empty version space or, more rarely, a misleading unanimous output. Misspecification is more fundamental: the learner can retain a single internally consistent explanation that is incorrect outside the demonstrated context. In the omitted-condition experiment, 100\% apparent certification coexists with 59.55\% error on the unobserved branch. This does not contradict Proposition~\ref{prop:correct}, because the realizability assumption is violated. Rather, it shows why consistency within a class and adequacy of that class must be evaluated separately. The bounded repair illustrates how a diagnostic observation and a teacher-supplied predicate can restore consistency with a more expressive grammar, but the additional supervision is essential. A general learner would need a mechanism for proposing and testing previously absent explanatory structures.

\section{Limitations and Threats to Validity}\label{sec:limitations}
The framework intentionally assumes exact categorical states, supplied semantic roles, and a known finite grammar. Therefore, the study isolates evidence sufficiency rather than solving perception, role discovery, physical control, or general concept learning. The 400 main tasks share a single action family, so results support transfer to new encoded scenes under that family, not transfer to arbitrary actions. The corrupted-label study evaluates synthetic output errors rather than noisy visual perception, and the misspecification analysis uses one constructed missing-condition mechanism over 200 scene-set replicates. The repair depends on human-provided model alternatives and the correct missing predicate.

Computationally, exhaustive enumeration is feasible for the 324-program grammar, while exact minimax acquisition is evaluated only on eight-program restrictions. The study does not establish scalability to open-ended program synthesis. Costs in the main evaluation represent demonstration labels, not measured human teaching effort, physical resets, or foundation-model pretraining and inference. Statistical intervals describe the sampled task generators; the study was not preregistered, the three-label comparison is descriptive, and exploratory analyses reuse specified subsets or vary settings after the main run without multiple-comparison adjustment. These boundaries define the interpretation of this preliminary study and motivate further investigation.

\section{Implications for Neuro-Symbolic and Foundation-Model Learning}\label{sec:future}
The finite framework suggests a possible interface for learning from visual or natural-language demonstrations. A vision-language model could propose objects and uncertain role bindings; a language model could generate candidate action programs; an independent checker could test their predictions against annotated transitions; and an acquisition planner could choose observations that separate competing explanations. The implemented study isolates the latter two functions when the candidate space and symbolic inputs are supplied.

Extending this interface requires more than generating multiple plausible programs. Candidate-class recall, representation misspecification, and observation uncertainty must be explicitly evaluated. Future work should consider learned object and role representations, evidence-driven grammar refinement, and different forms of additional supervision, such as a new visual view, verbal clarification, or physical intervention. Evaluations on unseen action families, independently annotated demonstrations, and sealed test sets would help establish whether gains persist under matched prior-information and computational budgets. 

\section{Conclusion}\label{sec:conclusion}
This preliminary study investigated the conditions under which a small set of demonstrations is sufficient to justify an action prediction. By combining an explicit role-based grammar, evidence-consistent version spaces, and cost-aware acquisition, we distinguish target prediction certification from complete action-model identification. The finite formulation provides a conditional correctness guarantee, an exact small-instance worst-case acquisition policy, and a criterion for identifying when available evidence cannot resolve predictive ambiguity.

Experiments across 400 synthetic tasks demonstrate that target-directed acquisition can certify requested predictions with fewer labels than conventional global uncertainty reduction, while leaving other contexts less accurately predicted. The failure analyses further show that agreement is not a substitute for representational adequacy: a misspecified grammar may yield complete apparent certification with substantial error. The teacher-assisted repair illustrates the value of diagnostic evidence while exposing the additional knowledge needed to revise an inadequate explanation.

Together, these findings provide a reproducible reference for investigating evidence-aware learning. They suggest that data efficiency should be assessed not only by the number of demonstrations required, but also by the scope of justified predictions, the availability and cost of distinguishing evidence, and the adequacy of the explanatory representation. This separation offers a concrete foundation for future work on reliable neuro-symbolic and multimodal learning systems.

\end{document}